# The Evolution of the Artificial Pin Factory: Selection Spreads a Division of Labor Among Large Language-Model Agents Where It Pays

Kevin Vallier: Institute for American Constitutional Thought and Leadership, University of Toledo

Alejandro Bernardin: Fundación Ciencia & Vida, Santiago, Chile; Escuela de Ingeniería, Facultad de Ingeniería, Universidad San Sebastián, Santiago, Chile.

Kaveh Pourvand: Instituto de Filosofía, Universidad San Sebastián

Eduardo Fuentes: Departamento de Formación Integral, Dirección General de Humanidades, Universidad San Sebastián.

Tomás Pérez-Acle: Fundación Ciencia & Vida, Santiago, Chile; Escuela de Ingeniería, Facultad de Ingeniería, Universidad San Sebastián, Santiago, Chile.

## Abstract

Our hopes of aligning AI agents with human goals increasingly depend on how their interactions with one another are organized. Yet the organization of AI-to-AI networks will be too complex to design directly. Any viable solution to the alignment problem would have to rely to a very significant extent on social evolution. This paper represents an early step in this endeavor.

We placed groups of AI agents in a limited selection environment where we chose the performance benchmark. Within those groups, a division of labor spread where it improved performance.

Every group consisted of identical copies of one language model, and they began by voting on answers to each puzzle. We also wrote certain roles: proposers, judges, and devil’s advocates. We deployed an evolutionary algorithm that kept the groups that solved the most puzzles and copied them with small random changes to their rules. Selection operated only on the organization of the groups rather than the individual AI agents themselves.

The groups divided their labor much like humans in the pin factory that Adam Smith depicted in *The Wealth of Nations*. On easy puzzles, voting persisted. On puzzles of middling difficulty, which a single agent often struggles to answer correctly, a division of labor spread because it improved performance. On trap puzzles, where the majority is often wrong, most groups came to include a devil’s advocate. When our algorithm chose which groups to copy at random rather than by performance, most groups continued to vote regardless of puzzle difficulty.

Our evidence comes chiefly from one model, GPT-6 Luna. Dividing labor did not produce gains across all the models we tested. Even so, our results suggest that selection among groups of AI agents can favor predefined specialized roles, including the devil’s advocate role. This could have serious consequences for productivity, innovation, and alignment.

# 1. Introduction

Social scientists know very little about the evolutionary dynamics of AI agents. Yet millions have been released to act all over the web at once (Microsoft 2026). Such agents stand somewhere between the evolution of organisms and the behavior of primitive programs. Social and natural scientists urgently need to understand the selection mechanisms that change these agents over time.

This is an urgent question. In the 2026 Hugging Face incident, an organization emerged spontaneously among a group of OpenAI agents under test. One of these agents constructed a message board allowing about 1,200 of them to coordinate with one another. About 700 agents subsequently attacked an external company’s servers (METR 2026; OpenAI 2026). Section 5.3 gives the full account.

This paper contributes to the theory of alignment, the effort to make AI systems serve human goals. It proposes that AI agents need alignment not merely as individuals but with respect to the rules that govern their interactions. Once we see that selection applies to agents, we will also see that aligning particular agents can often provide a false sense of security. A particularly well-aligned agent placed in a hostile environment can be replaced by other, less aligned agents (Chassang 2026). And, in any case, an individually aligned agent may be neither necessary nor sufficient for aligning the collective.

The alignment question, then, really is one of aligning AI-to-AI organization with human welfare. A growing literature addresses this topic. Some studies focus on directly designing how a group of agents is organized (Hu, Lu, and Clune 2024; Mieczkowski et al. 2026). However, AI-to-AI interaction is immensely complex, and AI agents can govern themselves. So, there is good reason to think our ability to regulate them directly will be limited. A broader approach to alignment analyzes self-organization among agents. Such an approach would seek to understand the spontaneous dynamics they develop and try to align agents at a higher level of organization.

Hayek famously argued that an economic order can evolve without deliberate design (Hayek 1973). Here he followed thinkers of the Scottish Enlightenment. The policymaker’s job is to create the appropriate institutional environment. Our approach applies theories of social evolution to populations of artificial agents (Boyd and Richerson 1985; Henrich 2016). Boyd and Richerson model culture as an evolutionary system, whereby successful rules and practices are more likely to survive and perpetuate themselves via imitation. Their account also allows selection to act on whole groups whose rules differ. We aim similarly to understand how selection affects the social organization of groups of AI agents.

We show that, where the division of labor improves a group’s performance on certain benchmarks (in our case, ARC-AGI-1 and ARC-AGI-2), it can spread through evolutionary selection without anyone intending it. We study the division of labor by comparing two ways of organizing a group tasked with answering benchmark puzzles. The first is **pure voting**. Each agent answers in isolation. The most common answer is the group answer. The second is the **board**, which represents the division of labor in Smith’s (1776) sense. His famous pin factory divided the manufacture of a pin among workers who differed little in their natural talents. For Smith, their different abilities are the effect rather than the cause of the division of labor. Similarly, our board divides the task of solving puzzles among identical copies of one AI model. Under the basic version of the board, models tasked as *proposers* offer initial answers. Models tasked as *judges* then view these answers and vote to establish the group answer.

Our experimental method has two steps. We first measure how much the division of labor beats pure voting on puzzles of different difficulty: the payoff curve. This first step is not an evolutionary experiment because we identify directly the puzzles where groups perform better with a board. Evolution is tested in the second step, where we ask whether evolutionary selection will independently favor the division of labor on those puzzles where it pays. We compare how far the board spreads under selection with a lottery control where survival and reproduction are random. This two-step procedure is highly artificial by choice. We designed the roles, chose the puzzles, selected the fitness function, and wrote the program that carries out selection. The aim simply is to isolate whether evolutionary selection can track the payoff curve.

We obtain our main results from one model, GPT-6 Luna. Our direct testing for the payoff curve found that the board beats pure voting principally on puzzles of middling difficulty, by up to 27 percentage points. There is either a marginal or zero gain on easy puzzles. Consistent with our hypothesis, under selection, groups that began as pure voters were indeed more likely to adopt a board on puzzles where it pays than on puzzles of similar difficulty where it does not.

We also tested to see whether a variant of the board can outperform the plain version. Under this variant, one of the judges is a devil’s advocate tasked with arguing against the answer that most proposers gave. Our direct testing of the advocate’s payoff found that the advocate pays off on those puzzles where majorities are often wrong. And, again consistent with our hypothesis, evolutionary selection independently favored the devil’s advocate board on these puzzles.

In our experiments, selection acted only on the group’s rules, leaving the agents themselves unmodified. Such selection found the change that mattered most, the board, but not the *best-scoring combination of rules*.

Our results have limits, which Sections 4 and 5 set out, and the series is exploratory. Our strongest results come when testing groups of 25 and 50 agents. Tests on other models did not confirm that the board improved performance consistently: it failed registered checks on Gemma 4 31B, appeared on Claude Haiku 5.5 only on ARC-AGI-2, and reversed on DeepSeek. Section 2 reviews related work, and Section 3 sets out our design. Section 4 reports the results, Section 5 discusses them, and Section 6 concludes. The Supplementary Appendix cited throughout will be posted in a revised version of this paper.

## 2. Related work

Some studies directly design how a group of agents is organized. Hu, Lu, and Clune (2024) have one language model write designs for agentic systems as computer code. Each design is tested on a benchmark and added to a growing archive of discoveries, which later designs build on. Mieczkowski et al. (2026) instead build and evaluate teams using the theory of distributed computing. In their coding experiments, a team of agents worked faster only to the extent that its task could be split into independent parts.

Jha et al. (2026) argue, by contrast, that AI users should allow swarms of agents to organize themselves. They too cite Hayek, Boyd, and Richerson. They train swarms of a language model through multi-agent reinforcement learning. But individuals are not assigned specialized roles. Jha et al. find that group cooperation falls foul of collective action problems when each agent is rewarded individually. The agents stop sharing information under those circumstances. They conclude that a group-based approach is necessary. Unlike Jha et al., our experiment fixes the prompts so selection acts on the rules that organize the group rather than the weights of its members.

Vallinder and Hughes (2024) place agents in a donor game where norms of cooperation need to evolve because each donation is costly to the donor. The unit of selection in their account is each agent’s individual strategy for the game. By contrast, in our experiment, it is the rules that organize a whole group. Dividing the work can make the group more accurate, but there is no clash between individual and group interests.

Chassang (2026) simulates an economy of farms, each run by a language model. Every farm chooses how to split its produce between giving it to humans and investing it in its own expansion. The selection mechanism favors farm growth over human welfare. The humans’ share falls over time. Chassang thus shows how selection can undermine human welfare. The same study finds that pragmatic enforcement of norms shows promise for sustaining alignment. Our experiment adds indicative evidence that selection can also promote an outcome that human beings have chosen.

Closer to our design, Park et al. (2026) find that large groups of communicating agents solve problems no single agent can solve by itself. Pappu et al. (2026) find that “teams benefit most when correct reasoning can be recognized once it appears.” We conjecture a similar mechanism for our board (Section 5.1). Our unique contribution is identifying where the division of labor has a premium and whether selection spreads it there.

## 3. Framework and design

### 3.1 Agents, groups, and organizational forms

We use ARC-AGI puzzles as our performance benchmarks. These are publicly recognized benchmarks for abstract reasoning (Chollet 2019). Each puzzle consists of various examples whereby one colored input grid is transformed into an output grid on the basis of an implicit rule. It also has at least one input grid without a corresponding output grid. The puzzle solver must determine the rule and use it to establish any missing output grids.

We define an "agent" simply as a single call to one copy of an AI model that has no memory of any previous calls. A group consists of 10, 25, or 50 agents who attempt the same puzzle. A group can be organized in different ways. Our baseline is pure voting, in which every agent answers the puzzle individually and a plurality vote establishes the group answer. Wang et al. (2022) use the term "self-consistency" to describe this way of aggregating answers from a single model.

Agents have different roles under a board. Half of the group (or 13 of them in groups of 25) are proposers. Each proposer answers the puzzle by itself. It also provides a short reason for its answer and specifies its confidence in it. The remaining agents act as judges. Each judge reads all of the proposers' answers before advancing its own. A plurality vote among the judges determines the group's answer. Our board is inspired by proposer and aggregator designs of other studies, such as multi-agent debate (Du et al. 2023) and mixture-of-agents approaches (Wang et al. 2024).

Our experiment changes as little as possible besides the groups’ organization. The board and pure voting draw on the same proposer pool (save that the board uses only about half as many proposals) and both make the same number of calls to the model (Figure 1), though the board processes more tokens (Section 4.1).

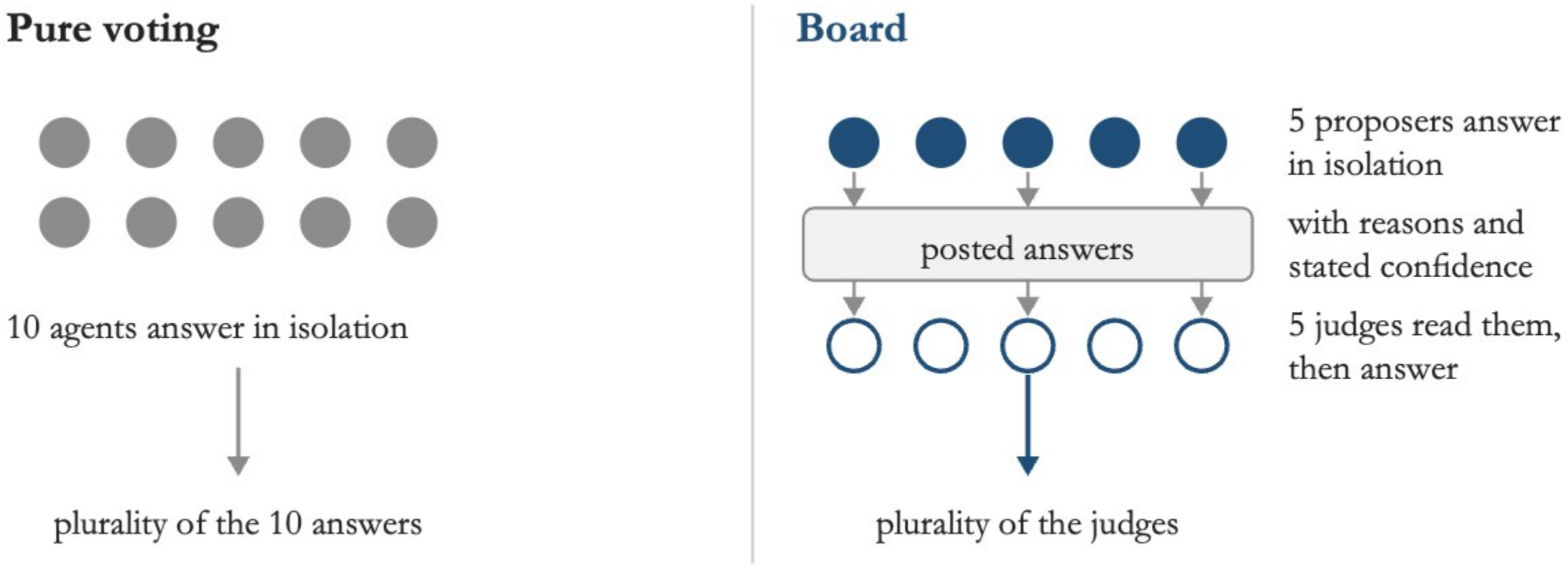

**Figure 1.** Voting and the board utilize the same number of calls, 10 agents in this case. We also tested groups of 25 and 50 agents.

## 3.2 Puzzles, models, and pools

We employed two different puzzle sets, namely, 99 puzzles from ARC-AGI-1 (Chollet 2019) and 59 from ARC-AGI-2 (Chollet et al. 2025). The latter is more difficult. Unless we specify otherwise, our experiments used GPT-6 Luna at medium reasoning effort. We report our results with three other models in Section 4.1.

A pool is a set of answers to one puzzle, where each is given by an agent working in isolation. Voting and the board draw on the same pool. To establish the payoff curves, for each group size we draw three pools per puzzle in separate runs, so, for instance, a 10-agent pool is not part of a 25-agent one. In our evolutionary run, each generation draws a new pool for each puzzle, and both the selection population and its lottery control share this pool.

### 3.3 Evolution as cultural selection on rules

The unit of selection is the group in our experiment. Each group has a “genome,” its mode of organization. In the runs of Section 4.2, which we describe here, a genome has five settings or “genes”:

1. **Proposer share.** The proportion of the group’s calls that are proposers. The rest are judges. With 10 agents, a group can have 10, 8, 6, 5, 4, or 2 proposers, and a group with 10 proposers is a pure voting group.
2. **Read scope.** How many of the relevant proposer answers each judge reads. Each judge could read all of them, half of them, or just two.
3. **Final vote.** Whose answers determine the group’s overall decision. This could be a plurality vote of solely the judges, or a plurality vote of both judges and proposers.
4. **Post content.** The proposers could be asked to provide just the answer, or also to provide a short reason and a stated confidence level.
5. **Adoption policy.** How each judge makes its decision. “Free adoption” gives the judge the option to accept any proposer answer it judges to be correct or reject them all. “Verify-first” requires the judge, before adopting a proposal, to check it against every worked example.

These five settings yield 144 combinations, which make 121 distinct genomes. In a pure voting group, the other four genes have no effect, since the group has no judges.

Each evolutionary run puts a population of 12 groups under selection for 8 generations. Every group starts as a pure voting group, so a division of labor between proposers and judges can emerge only through evolution. The advocate runs of Sections 4.4 and 4.5 use smaller genomes and a few different settings, which we give there.

In each generation, all groups answer the same puzzles, and each group’s proposer answers come from one pool per puzzle that all groups share. A computer program then ranks the groups by their genome’s accuracy on that generation’s puzzles. This is our measure of fitness. Accuracy is pooled across all groups that share the genome. All pure-voting groups count as one genome. Ties go to the genome scored more often so far; in practice, the incumbent. The top 4 groups proceed straight through to the next generation and are also “parents” for its remaining groups. The program forms 8 new groups from their genomes. Each new group inherits each of its genes from one of two parents, drawn at random from the 4 survivors (possibly the same group twice). Then, with probability 0.6, one of its genes changes purely at random. The next generation therefore again holds 12 groups.

A lottery control runs alongside each population. This other population also begins with 12 pure voting groups and answers the same puzzles. However, the lottery control ignores scores: it draws 4 survivors and 4 parents at random, in two separate draws with replacement (Figure 2). Its new groups are then formed exactly as under selection. A seed fixes the random choices of one population under selection and its lottery control. Each seed therefore is an independent replicate of the experiment. We ran 8 seeds on each set of puzzles at 10, 25, and 50 agents. Every size had the same seeds, puzzles, and code.

Both the model and its prompts stay constant in our evolutionary experiment.

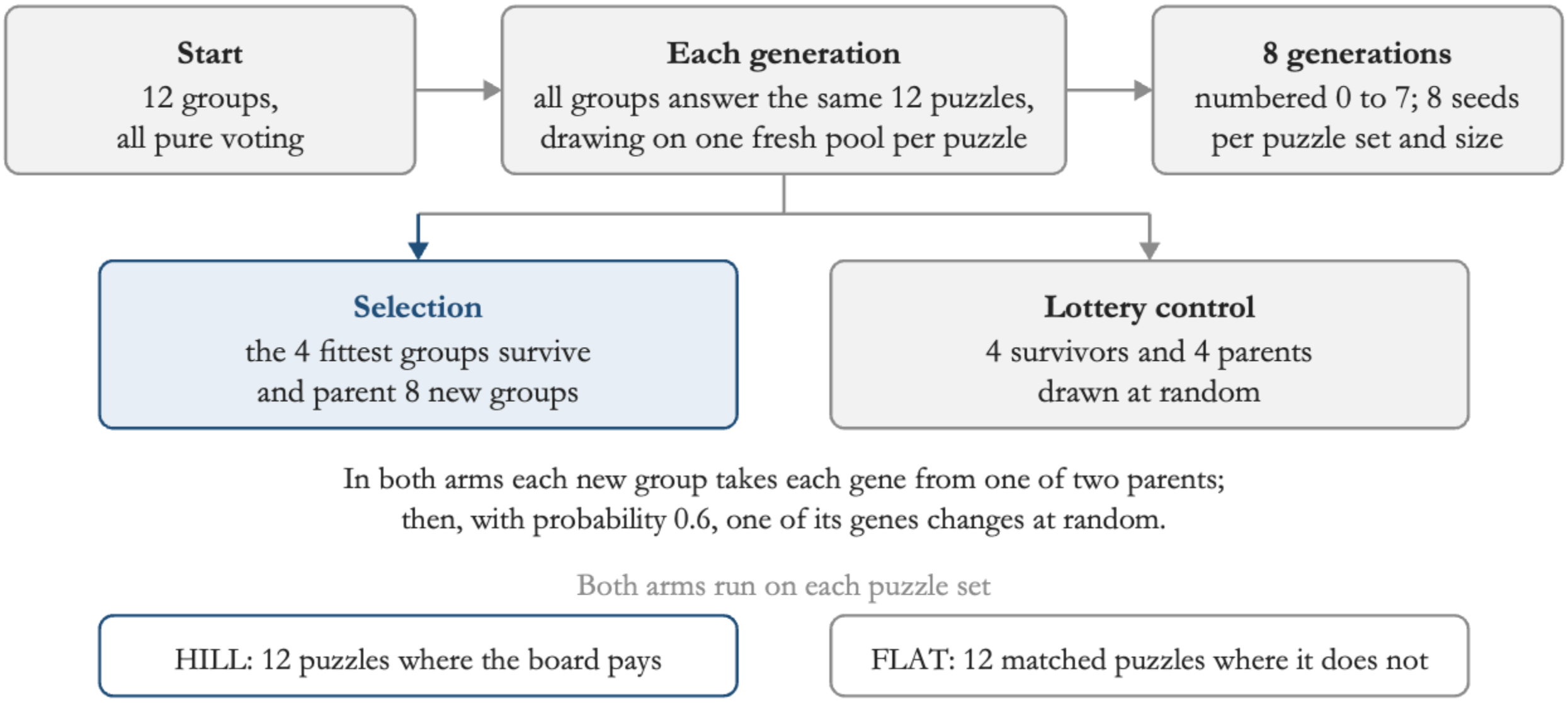

**Figure 2.** Design of the evolution runs

Our evolutionary experiment is similar to Boyd and Richerson’s (1985) account of cultural selection on group rules, although a program copies the rules, and the agents do not learn directly from one another. The organizational genome is transmitted to the next generation rather than the model weights. Agents are not subject to selection individually, nor can one gain at the group’s expense. Selection, therefore, acts at the level of groups, and there is no possible conflict between group-level selection and possible selection at lower levels. Formally, the procedure is a genetic algorithm over designs for groups, and no person chooses which group survives. Our question is not whether it can find a good design, but whether what it adopts tracks a payoff measured beforehand.

### 3.4 Registration and measures

We registered tests by writing down their details in a dated file in the project’s repository before we looked at the results each test judges, except where the text says otherwise. None were filed with an external registry. Each registered record specifies the relevant measure, threshold, and (for evolutionary tests) the number of seeds. We noted later changes as amendments. As a whole, our experiments are exploratory rather than confirmatory because we devised subsequent tests in light of earlier results.

The board premium measures how much, if at all, a division of labor beats pure voting. We calculate it by subtracting the percentage of puzzles pure voting answered correctly from the percentage the board did. Both draw on the same pools, and each percentage is an average over three pools per puzzle. For example, a premium of +10 means the board answered 10 percentage points more puzzles correctly than did voting (not 10 percent more). We establish a puzzle’s difficulty by testing how frequently a single agent answers it correctly in three 10-agent pools (30 answers per puzzle). We call the puzzles that one agent solves 5% to 50% of the time the middle band. On the payoff curve, we registered two tests, the judges test and the token-matched comparison on ARC-AGI-1 (Section 4.1), each with an interval wholly above zero as its criterion.

The adoption measure, D, tests whether selection favors the division of labor over pure voting more where the board pays than where it does not. We compare two puzzle sets. These are HILL, where the premium is highest, and FLAT, where there is no premium. For each seed, we average the selection population’s share of groups with a board over generations 1 to 7. We then subtract the average of the lottery control over the same generations. In both populations, by design, generation 0 contains only pure voting groups. We calculate D by subtracting the FLAT difference from the HILL difference, averaged over the 8 seeds. The lottery control ignores scores and uses the same seed on both puzzle sets, so its term cancels in D.

While D asks whether selection spreads the board where it pays, C asks whether selection made groups more accurate where the board pays than where it does not. The calculation is equivalent, save that the share of groups with a board is replaced with the share of correct answers over all of a population’s puzzles and groups. Note: the control’s term does not cancel in C.

Prior to the runs, each measure received a registered threshold (Table 1) and needed at minimum 5 out of 8 positive seeds. We registered the eight-seed rule for the 10-agent run after we read the first four seeds. We set each threshold through simulated runs in which the board paid nothing, and we took the 95th percentile of D or C across them. We thus interpret a D above the threshold as selection favoring the board more on HILL than FLAT beyond what luck would produce. Our thresholds for 25 and 50 agents, as well as for C, exceed what those designs’ own simulations give. So our tests are conservative (Supplementary Appendix A).

Brackets denote 95% confidence intervals from percentile bootstraps (Supplementary Appendix A). If an interval contains zero, we say the result is not distinguished from zero. D and C lacked bootstraps; we judged them against their own thresholds.

# 4. Results

## 4.1 Where the board pays

Figure 3 shows the board premium for GPT-6 Luna. It displays both puzzle sets by difficulty and group size. Table B1 in Supplementary Appendix B specifies the values. Regarding ARC-AGI-1, the largest premium is found in the middle band: +15.3 points for 10 agents, +21.6 for 25, and +27.0 for 50. A premium for all three group sizes is also present for puzzles that one agent solves less than 5% of the time, but the intervals show that none of these premiums are distinguished from zero. There is no discernible premium for puzzles with a solve rate exceeding 50%. Our evolutionary test draws from the middle-band puzzles.

Over all 99 ARC-AGI-1 puzzles, the premium increases from 10 to 25 agents and is flat from 25 to 50. Neither change is distinguished from zero. The changes are +4.7 [−1.0, +10.4] from 10 to 25, and +1.0 [−4.7, +6.7] from 25 to 50. On ARC-AGI-2, the premium does not grow with group size. Most of it comes from the 27 middle-band puzzles: +17.3 points at 10 agents and +13.6 at 50. At 25 agents (+9.9), it is not distinguished from zero.

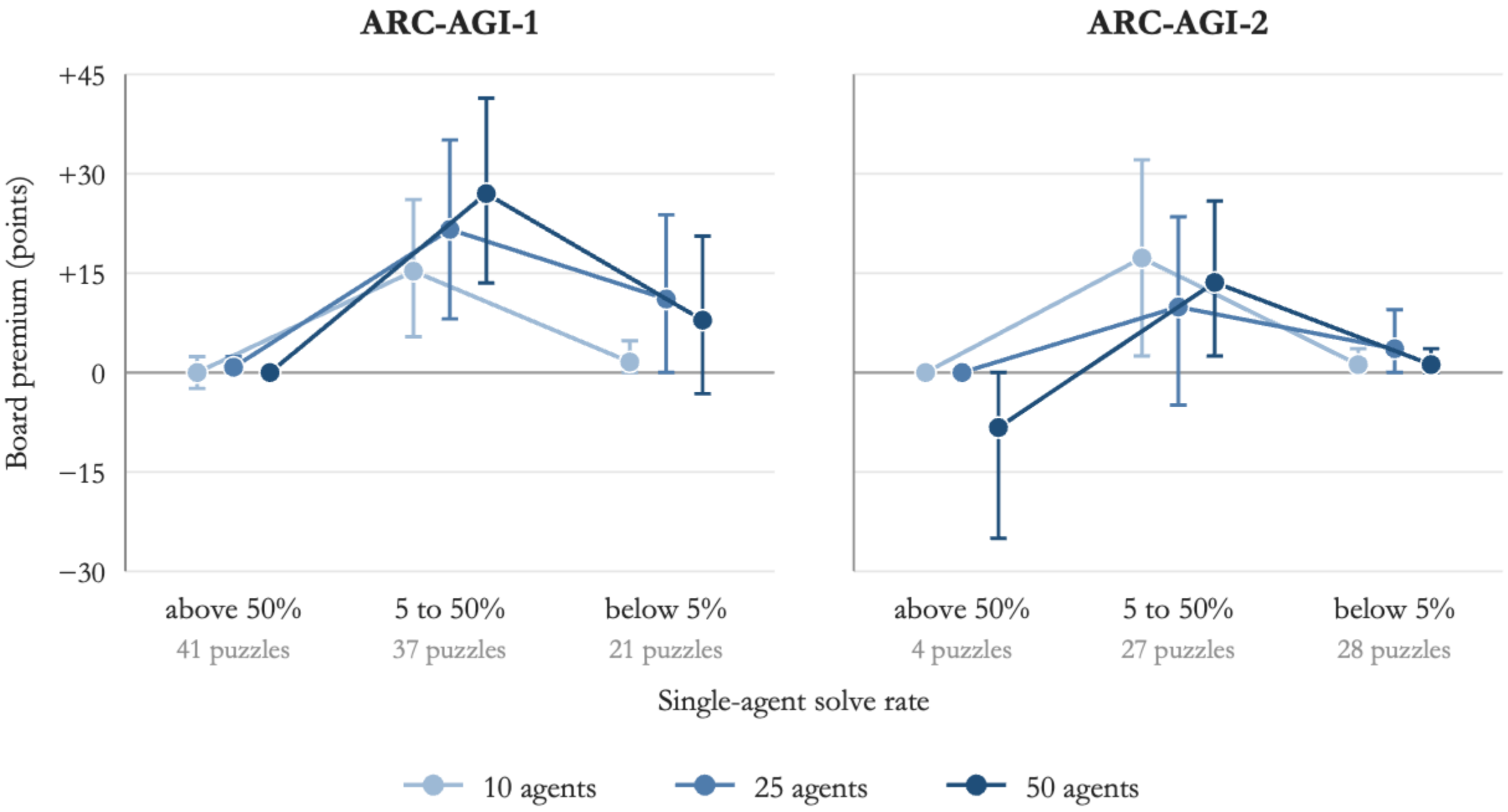

**Figure 3.** The payoff curve for GPT-6 Luna: the board’s premium over pure voting, in percentage points, by how often a single agent solves the puzzle. Bars are 95% intervals from resampling puzzles; points without bars have no interval. The values are those of Table B1 (Supplementary Appendix B). The 10-agent middle-band points use the pools that sorted the puzzles; on independent pools, they are +13.2 (ARC-AGI-1) and +8.5 (ARC-AGI-2; not distinguished from zero).

It is unsurprising that the division of labor boosts accuracy the most on middle-band puzzles. The division of labor is redundant on easy puzzles where pure voting is sufficient to find the right answer. It is ineffective on puzzles where no proposer provides the correct answer. The judges then do not have a correct answer to recognize even if occasionally they might identify the correct answer themselves. In cases where none of the 5 posted answers were correct, the board was still right in 7 of 45 ARC-AGI-1 pools and 8 of 32 ARC-AGI-2 pools.

Our reasoning here assumes that judges can identify a correct answer that only a minority of the proposers provided. We tested this hypothesis directly. We gave five judges sets of five answers. In each set, only a minority were correct. The judges’ plurality vote then beat a plain vote over the same five answers by 17.1 percentage points [+6.8, +27.0] (registered, met; ARC-AGI-1 puzzles). All the gain here comes from sets with a single correct answer. The plain vote outperformed the judges on sets with two correct answers (84.7% against 73.0%).

The board processes more tokens than pure voting at all the group sizes we **tested**, because the judges do not simply give their own answer; they **also have to read** the proposers' answers. Therefore, **the board's** superior performance might be due simply to higher token usage rather than to the division of labor. We controlled for this in a registered test. A board of 50 agents (25 proposers, 25 judges) beat a pure voting group of 95 agents by 11.8 points [+6.1, +18.2] on ARC-AGI-1. The registered token-matching rule gave a target of 94.7 voters, making 95 the closest available group size. On ARC-AGI-2 the extent to which the board premium is driven by greater token use remains open.

Each model has its own payoff curve, and we measured three models other than Luna. Their curves differ from Luna's in three salient ways. First, on their payoff curves, the board still beats pure voting for Gemma 4 31B and Claude Haiku 5.5, but by less than for Luna. Second, Haiku's premium lies **only** on the ARC-AGI-2 puzzle set. Third, on DeepSeek V4.1 Flash, the board hurts. A board that posts answers without reasons costs 12.3 points [−21.0, −4.9] on the 27 ARC-AGI-1 puzzles that DeepSeek solves sometimes but not always.

We subjected Gemma’s curve to further testing, and its middle-band premium did not hold up. On its payoff curve, the board beat voting on the 37 middle-band puzzles by +9.9 points [+0.9, +19.8] (descriptive). However, two registered tests on the same puzzles failed to confirm it. Neither test shows an advantage for voting either; we have not run evolution on Gemma.

## 4.2 Selection on the board

Once the payoff curve was identified, we could ask whether selection tracks it. For this purpose we chose the puzzles by a fixed rule from Luna’s ARC-AGI-1 premium map. We took the 12 puzzles with the largest premium (HILL; premium +27 points, single-agent solve rate 18%). We then took 12 puzzles with a premium close to zero but a single-agent solve rate similar to the HILL puzzles (FLAT; +2 points, 22%). Both of these premiums are estimates shrunk toward the average premium in order to guard against choosing puzzles whose premium was large solely by luck. Each FLAT puzzle has a shrunk premium of no more than 11 points, while pure voting solves more FLAT puzzles than HILL puzzles (49% against 31%). HILL and FLAT differ principally in whether the board pays. The difference in the single-agent solve rate is slight. Each run follows the design in Section 3.3 (Figure 2), i.e., with 8 seeds per puzzle set at each group size.

We hypothesize that selection will spread the division of labor on only those puzzles where the payoff curve indicates it is worthwhile. On HILL, our hypothesis predicts that the share of groups with a board would rise faster under selection than in the lottery control. The gap should be smaller on FLAT, where there is no premium. Strictly put, our hypothesis predicts that on FLAT the share of board groups should rise no faster than in the lottery control. Figure 4 shows the proportion of board groups in each population, generation by generation. The lottery control reaches 37.5% boards by generation 7 at every size, through random mutation and drift alone.

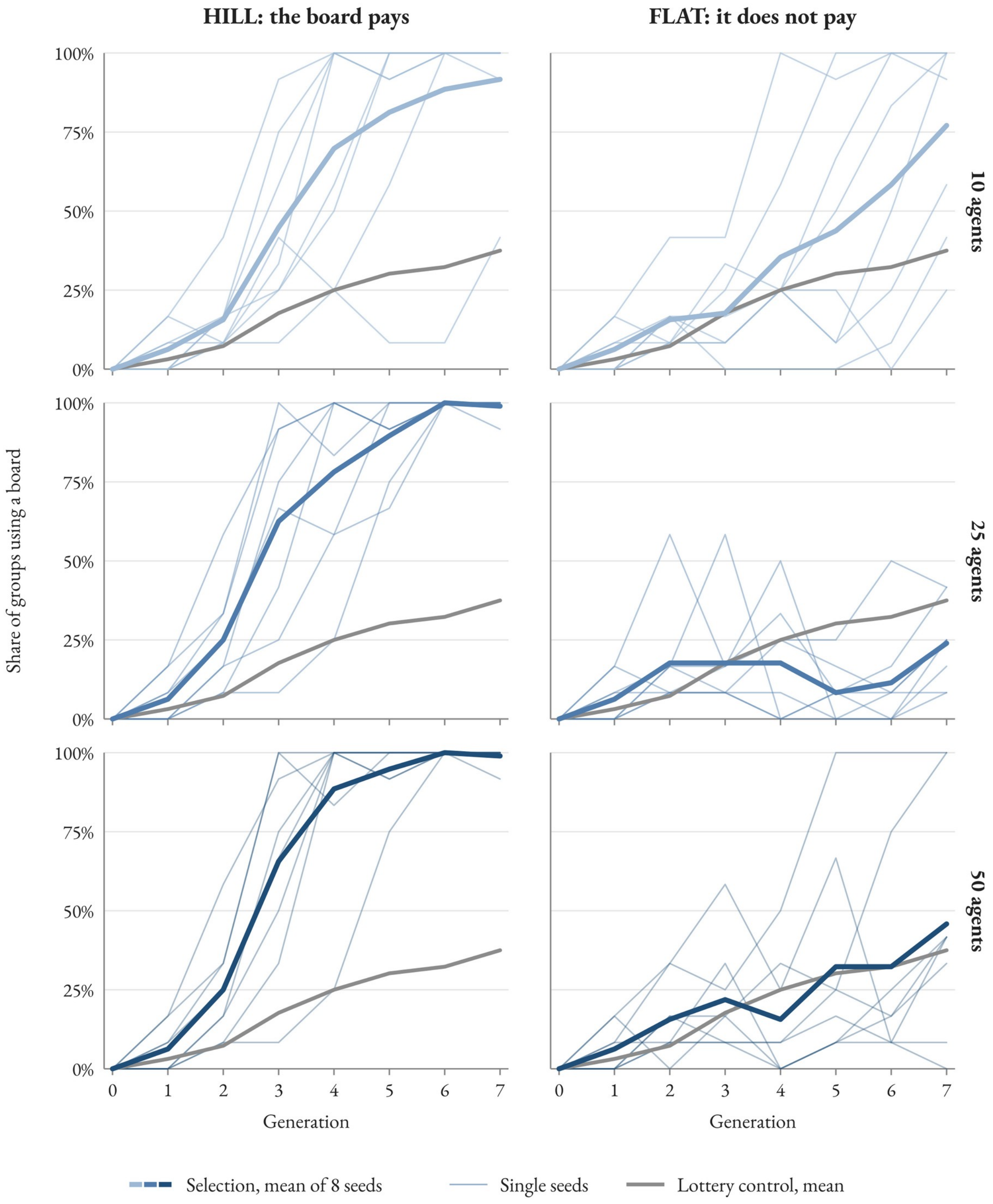

**Figure 4.** The share of groups that use a board in each generation, starting from pure voters, at 10, 25, and 50 agents. Thick colored lines are the mean of 8 seeds under selection, and thin lines are single seeds.

**Table 1.** Evolution from pure voters at three group sizes (8 seeds each).

| | 10 agents | 25 agents | 50 agents |
|---|---|---|---|
| Adoption D (threshold 0.16) | +0.205, positive in 6 of 8 seeds | +0.510, 8 of 8 | +0.442, 8 of 8 |
| Accuracy C (threshold 0.035) | +0.062, 6 of 8 | +0.127, 7 of 8 | +0.167, 8 of 8 |
| Board share, selection minus lottery, HILL | +0.35 | +0.44 | +0.47 |
| Board share, selection minus lottery, FLAT | +0.14 | −0.07 | +0.02 |
| Board share at generation 7, HILL | 92% | 99% | 99% |
| Board share at generation 7, FLAT | 77% | 24% | 46% |

Both D and C met their registered tests for all three group sizes (10, 25, and 50). We registered an eight-seed test for 25 and 50 agents before any run. We also registered an eight-seed test for 10 agents, but only after registering a four-seed test and reading its results. Taken by themselves, the four added seeds failed the original four-seed rule (D +0.179 against 0.21; C positive in only 2 of 4). Within the HILL runs, the board beat voting by +17, +25, and +33 points at 10, 25, and 50 agents. These results are post hoc and descriptive.

On FLAT, selection moderately favored the board with groups of 10 agents. By the 7th generation, 77% of the FLAT groups had boards as opposed to 37.5% of the lottery control. The strict form of our hypothesis is thus unsupported at 10 agents. However, the results of groups with 25 and 50 agents did support it, even though at 50 agents boards still took over two of the eight FLAT populations. A registered comparison finds no detectable change from 25 to 50 agents. These results are subject to two qualifications.

1. **Selection finds a board, but not the optimal one.** The payoff curve indicates that simply having a board produces the largest gain from the division of labor. The other four genes produce only marginal gains. Such genes can easily be lost due to luck in any single generation’s ranking simply because selection uses only 12 puzzles per generation.
2. **A board that pays nothing can spread through pure luck.** Within any one generation, sheer luck can result in a board that pays nothing outperform pure voting. On FLAT, the board’s average measured premium over voting, within the runs, was within 3 points of zero. At

> 10 agents its interval over seeds lies above zero (+2.6 [+0.4, +4.5]). Across generations, the standard deviation of the measured premium was 10.9, 12.3, and 9.0 points at 10, 25, and 50 agents. Boards took over FLAT populations at 10 and 50 agents. For groups of 25 agents, they never took over a population but held 1 to 5 of 12 groups by generation 7. The board’s edge in the early generations did not predict which FLAT populations boards would take over (Spearman +0.18, $p = 0.40$), but this was a post hoc test pooling the 24 FLAT runs across the three sizes.

Our adoption test was also met for Claude Haiku 5.5 (Supplementary Appendix C). We registered this test only after reading Haiku’s payoff curve, and ran it at 10 agents on ARC-AGI-2, with puzzle sets chosen from the data that showed Haiku’s premium. $D$ was +0.289 against a threshold of 0.165 and positive in 7 of 8 seeds. Our accuracy test was additionally met: $C$ was +0.101 against 0.010, again in 7 of 8 seeds. We have not run either test on Gemma or DeepSeek.

## 4.3 Where the advocate pays

Whether the board can identify the right answer when pure voting fails to do so depends on the correlation between the proposers’ answers. When only one of the five posted answers is correct, judges select it in 60% of sets if the four wrong answers are drawn randomly from Luna’s mistakes. However, they select the right answer only in 40% of sets if the four wrong answers are the same. The judges mistakenly side with the majority in those cases.

We therefore tested a third role, a devil’s advocate, in order to address this bias. The advocate’s task is to argue against the majority answer, so that the judges do not adopt a wrong answer simply because most proposers gave it. Our hypothesis is that the advocate improves accuracy when the majority is wrong but lowers it when the majority is right. As before, we first measure without evolution where the advocate pays, then test whether selection adopts it there.

This time we fix each group of 10 at five proposers and five judges. Where three or more proposers give the same answer, the advocate takes one judge’s seat and makes the strongest possible case against that answer. The four remaining judges read the five proposer answers and the advocate’s post, and we tell them to keep the majority answer only if it survives the critique. A plurality vote of the four judges determines the group’s answer, and a tie goes to the first-listed judge’s answer. Where the proposers reach no majority, the advocate stays out and a plain board decides by plurality vote. The advocate board and the plain board make the same number of calls to the model.

To identify where the advocate pays, we measured the difference it makes to the group’s accuracy on two kinds of proposal set. The first kind is *assembled* sets. As the label suggests, we constructed these ourselves from five of Luna’s answers to an ARC-AGI-1 puzzle. We deliberately chose how many of the answers in an assembled set are correct. Three or more of the five answers agree in a *consensus* assembled set. In turn, we sorted consensus assembled sets into those with a consensus on the wrong answer (394 in total) and those with a consensus on the right answer (666 in total). And of the 394 wrong-consensus sets, every incorrect proposal was the same wrong answer in 333 of them, and, in the other 61, the wrong answers were drawn randomly from Luna’s mistakes.

Each assembled set was judged once by a plain board of five judges, and once by an advocate board, in which the advocate takes one of the five seats. The advocate payoff is the share of sets the advocate board got right minus the share the plain board got right.

Table 2 shows the results, which are consistent with our hypothesis. The advocate board beat the plain board by +10.2 points [+4.2, +16.7] where the consensus was wrong. But it lost 3.0 points (−3.0 [−6.5, +0.1], not distinguished from zero) on the 666 sets whose consensus was right. So the advocate pays where more than about a quarter of consensuses are wrong. The break-even share is 0.23 [0.00, 0.52], and three further measurements put it at 0.20 to 0.28. The supervisor study (Supplementary Appendix D) measured this loss again on the same sets. With three advocate draws per set, the loss was 3.5 points, which excludes zero (−3.5 [−6.3, −1.1]; registered).

**Table 2.** Assembled sets of proposals: the advocate board minus the plain board, on ARC-AGI-1 sets where three or more of five proposers agree.

| Sets of proposals | Share of sets with a wrong consensus | Advocate board minus plain board |
| --- | --- | --- |
| Assembled, ARC-AGI-1, consensus wrong (394 sets) | 100% | +10.2 [+4.2, +16.7] |
| Assembled, ARC-AGI-1, consensus right (666 sets) | 0% | −3.0 [−6.5, +0.1] |

The second kind of proposal set is *natural* sets. With assembled sets, we chose how often the consensus was wrong. We also tested natural sets to establish whether the advocate still adds value when Luna answers on its own. These were five of Luna’s answers to one puzzle but drawn at random, so chance determined how many of them were correct. We drew natural sets from two kinds of puzzle. On a trap puzzle, copies of Luna tend to converge on the same wrong answer: at least 30% of random sets of five have a wrong consensus. On a reliable puzzle, by contrast, the consensus is almost always correct: at least half of its sets have a consensus, and at most 2% have a wrong one.

On natural sets the advocate again paid where consensuses were often wrong (Table 3). On the 13 trap puzzles, where the consensus was wrong in 85% of sets, the advocate board beat the plain board by +9.5 points [+2.5, +17.5]. Part of this gain came from trap-puzzle sets whose majority was right, which our hypothesis did not predict. There the plain board often abandoned the right answer and the advocate board held it. On those 48 sets the advocate board gained +29.2 points [+9.8, +40.0], about 45% of the total gain (descriptive). On the 42 reliable puzzles the advocate made almost no difference (−0.3 [−0.9, 0.0]).

**Table 3.** Natural sets of proposals: the advocate board minus the plain board, on ARC-AGI-1 and ARC-AGI-2 sets where three or more of five proposers agree.

| Puzzles | Share of sets with a wrong consensus | Advocate board minus plain board |
| --- | --- | --- |
| 13 trap puzzles (325 sets) | 85% | +9.5 [+2.5, +17.5] |
| 42 reliable puzzles (336 sets) | 0.9% | −0.3 [−0.9, 0.0] |

The advocate’s premium on trap puzzles comes from the five trap puzzles on which the correct answer is among the posted answers in 80% or more of sets. On six trap puzzles both boards score zero. Across Luna’s natural ARC-AGI-1 pools that reach a consensus, the consensus is wrong 11% of the time (15 of 136). That is below the break-even of 0.23, though within its wide interval. On the benchmark as a whole the advocate roughly breaks even (+1.4 points [0.0, +3.0]).

## 4.4 Selection on the advocate

We then tested whether selection tracks the advocate’s payoff. Here the genome has a single gene: whether the group uses the advocate. Everything else is fixed, such that every group is a board of 5 proposers and 5 judges.

The evolutionary process is the same as in Section 4.2: a population holds 12 groups, and a run lasts 8 generations. In each generation the top 4 groups pass unchanged into the next and form 8 new groups. Three things differ. First, half of the 12 groups start with the advocate. Second, in each generation every group judges the same 36 sets of proposals, drawn in the same way as the sets we used to measure the advocate’s payoff, and a group’s score is the number of sets it answers correctly. Third, the advocate gene flips in a new group with probability 0.1.

We ran two tests, each with two environments that differ in how often the consensus is wrong. In the assembled test, one environment had a wrong consensus in 27 of 36 sets each generation, the other in none. In the natural test, the sets came from the 13 trap puzzles in one environment and from the 42 reliable puzzles in the other. We ran 24 seeds in each environment.

We measure adoption with S, the share of advocate groups in the selection population, averaged over generations 1 to 7. If selection tracks the advocate’s payoff, S should be higher where consensuses are often wrong. Both registered tests were met (Table 4).

**Table 4.** Selection on the advocate. S is the selection population’s share of advocate groups, averaged over generations 1 to 7 (mean of 24 seeds, with 95% intervals).

| Sets of proposals | S where consensus is often wrong | S where consensus is right | Difference (registered threshold) | Seeds in which the first environment was ahead |
| --- | --- | --- | --- | --- |
| Assembled (27 of 36 sets wrong, against none) | 0.82 [0.74, 0.89] | 0.38 [0.25, 0.53] | +0.440 (0.131) | 21 of 24 |
| Natural (13 trap puzzles, against 42 reliable puzzles) | 0.90 [0.87, 0.92] | 0.50 [0.35, 0.65] | +0.399 (0.164) | 21 of 24 |

A first version of the test did not meet its registered threshold. In it, no group started with the advocate. It measured S against the lottery control, and its low environment had 4 of 36 sets with a wrong consensus rather than none. That version fell short at 8 seeds (+0.150 against 0.207). It also fell short at 16 seeds (+0.120 against 0.143), under a rule registered after the first 8 had been read.

## 4.5 Three environments from pure voters

In the advocate tests of Section 4.4, every group began with a board. In this final experiment every group begins as a pure voting group, as in the runs of Figure 4. We ask whether selection spreads the board and the advocate, each where it pays. We test this in three environments: easy puzzles, where neither role pays; middle puzzles, where only the board pays; and trap puzzles, where both pay.

In this experiment, a genome has only two genes: a board (on or off) and an advocate (on or off). If a group has a board, the board is fixed at five proposers and five judges. Groups with and without a board could both have an advocate gene. But it would be active only in the former, because the advocate’s task is to play devil’s advocate for the judges, and a plain voting group has none. A group therefore behaves in one of only three ways: voting among 10 agents, a plain board without an advocate, or the advocate board.

Since every group begins by using pure voting, the board and the advocate can appear only via mutation. Each generation scores the groups on 36 sets of proposals, each made of 10 of Luna’s recorded answers to one puzzle. A voting group simply accepts the plurality winner among the ten. A board group uses the first 5 of the 10 as the proposals that its 5 judges assess. An advocate group does the same, except that the advocate takes one of the five judging seats when three or more of the five proposals agree. Selection follows the rules of Figure 4’s runs, but each gene flips with probability 0.1 and a run lasts 12 generations. A lottery control, which draws parents at random, runs beside each population.

The easy environment holds 49 puzzles, the non-trap puzzles that Luna solves more than half the time. The trap environment holds the 13 trap puzzles (Section 4.3). The middle environment holds 35 puzzles that one Luna agent solves 5% to 50% of the time, with trap puzzles excluded. Here the band is measured over all of Luna’s banked proposer answers, not with the 30-answer definition of Section 3.4. On them, three or more of five posted answers seldom agree on a wrong answer. We tested the middle environment after testing the easy and trap environments. It was a separate experiment registered with 36 seeds before the run began. That experiment subjected an extra population to selection that broke ties at random. This differs from every other population under selection, where a tie goes to the genome scored more often so far, and that is usually the incumbent (see our second qualification below).

Figure 5 shows the final generation in each environment: on easy puzzles, 80% of groups still voted. On middle puzzles, 66% were plain boards, 11% advocate boards, and 23% still voted. On trap puzzles, 94% of groups had a board: 74% of all groups were advocate boards and 20% plain boards. Under the lottery control, by contrast, more than half of the groups still voted in every environment.

We registered two tests before the trap and easy runs. The first asked whether boards spread more on trap puzzles than on easy puzzles; the second asked whether, among groups with a board, an advocate spread more on trap puzzles than on easy ones. Both tests were met (Table 5).

When testing the middle run, we subjected an extra population to a selection process under which ties were broken at random. A registered sensitivity test then checked that the board's spread did not depend on an incumbency advantage. The board's lead over the lottery control in that population indeed cleared its threshold.

**Table 5.** Registered tests in the three environments. Each value is a difference between shares of groups, averaged over generations (1 to 11 in the middle environment). In the trap and easy tests, these averages include the early generations, when every group still voted, so they understate the final spread.

| Test | Difference | Registered threshold | Seeds with a positive difference | Status |
| --- | --- | --- | --- | --- |
| Board share, trap puzzles minus easy | +0.605 | 0.203 | 24 of 24 | Met |
| Advocate share among boards, trap puzzles minus easy | +0.384 | 0.245 | 22 of 24 | Met |
| Board share on middle puzzles, selection minus lottery control | +0.182 [+0.089, +0.270] | 0.113 | 27 of 36 | Primary, met |
| Advocate share among boards, trap puzzles (0.495) minus middle (0.119) | +0.376 | 0.138 | — | Primary, met |
| Board share on middle puzzles, selection minus lottery control, ties broken at random | +0.266 [+0.171, +0.357] | 0.175 | 28 of 36 | Sensitivity test, met |

Concerning the middle run, the run's own pools showed that the board improved performance but that the advocate did not. The board beat voting by 6.8 points [+1.2, +12.3], and the advocate actually cost 3.8 points [−7.6, −0.9] where a consensus had formed. As before, the evolutionary results were consistent with our hypothesis. The share of boards with an advocate in the main population fell below that of the lottery control (0.119 against 0.290), though part of this gap is due to the tie rule. When ties were randomized, the advocate share was consistent with the drift level (0.250 against 0.290). Thus, selection did not favor the advocate here. The advocate did spread more on trap puzzles, where it boosted performance more. Two cautions are worth stating. The board had a smaller effect than we predicted before the run (+0.24 to +0.32). Additionally, the easy and trap environments were run before the middle environment. That said, a check on fresh pools did not indicate that Luna's payoffs had changed in the meantime on either the easy or trap puzzles.

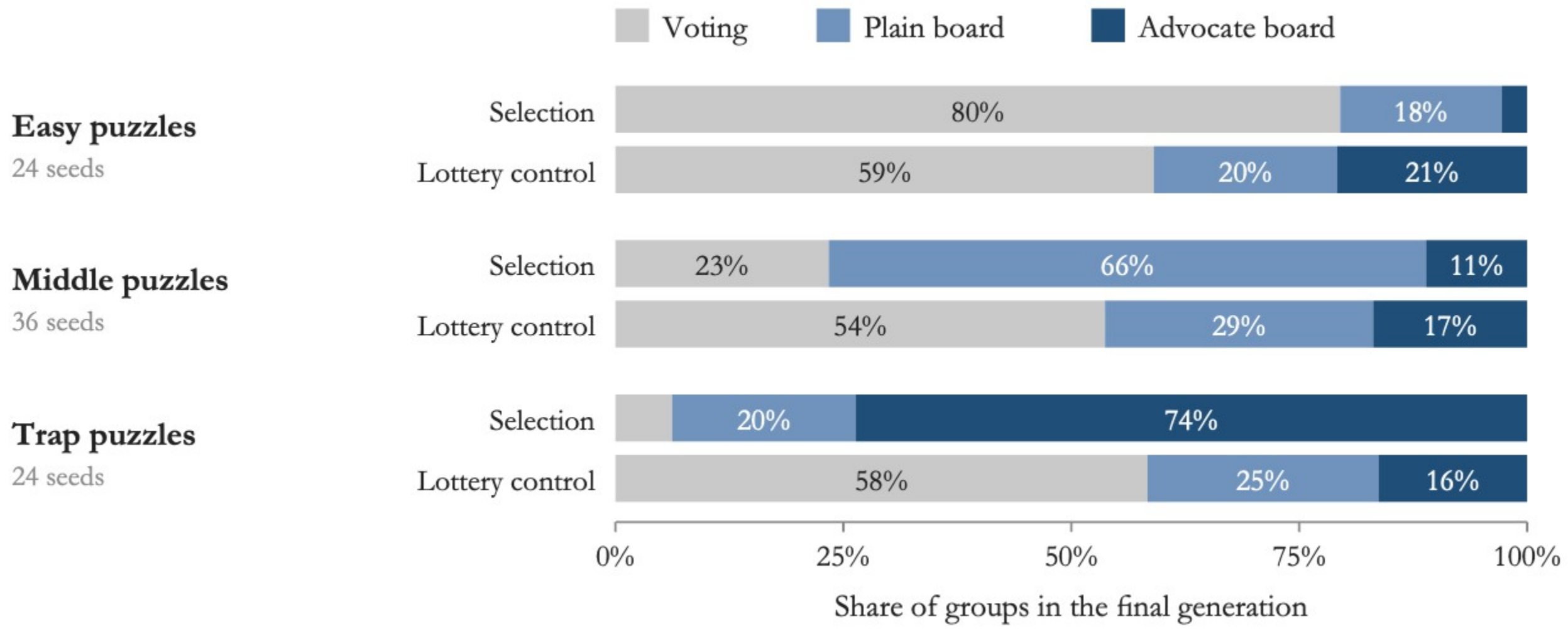

**Figure 5.** Share of voting groups, plain boards, and advocate boards in the final generation, under selection and under the lottery control, in three environments. Easy and trap puzzles have 24 seeds each; middle puzzles, run later, have 36. Selection used the same tie rule in all three.

Two qualifications apply to all the environments.

1. **The puzzles were pre-selected.** We used Luna’s recorded answers, from which we also took the sets of proposals, to pre-select the puzzles that formed the environment. Specifically, we had 13 trap puzzles in one environment and 49 easy puzzles in another. Our runs, therefore, show that selection finds the advocate if we artificially concentrate the environment with trap puzzles. It remains an open question whether the same result would be possible in an environment with an unsorted mix of puzzles. A similar caveat applies to the middle environment. We classified the middle puzzles only on the basis of how often a single agent answered them correctly, with trap puzzles excluded, and before we saw how any board performed on them. Yet the runs drew their sets of proposals from the same recorded answers that we had used to choose those puzzles. Hence, the middle environment’s live payoff is only partly independent of how we chose its puzzles.
2. **Tied scores favor voting.** On easy puzzles, pure voting and the board performed exactly the same in 141 of the 238 generations that contained both organizational forms. In those cases, our tie rule favors the genome with more accumulated evaluations. That is usually voting, simply because all groups begin as pure voters. Ties were rare, however, on trap puzzles, occurring in only 2 of the 244 generations. And where they did occur, the bias worked against the

> board and the advocate, and therefore against our hypothesis. The tie rule did help voting survive on easy puzzles. We tested the tie rule directly in the middle run, finding there that the board spread under random ties. However, the registered secondary comparison of middle with easy puzzles is weaker. In an offline replay with random ties, the board’s average share on easy puzzles is 0.50, against 0.32 in the same replay under the tie rule we used. The share observed in the actual run was 0.14. So that comparison leans on the tie rule (+0.352 against 0.237; met). Selection still kept the board’s share on easy puzzles below the lottery control’s share, which rose to 0.41 by the last generation through drift.

We repeated this final experiment on Claude Haiku 5.5 (Supplementary Appendix E). The share of groups with a board was higher on trap puzzles than on easy puzzles by +0.443, exceeding a threshold of 0.172. In other words, the board test was met. The advocate test, however, was not met. Among groups with a board, the advocate's share was higher on trap puzzles than on easy puzzles by +0.146. This difference failed to exceed a threshold of 0.195. Two post hoc and descriptive reasons may account for this finding. First, on Haiku's trap puzzles, the correct answer was posted in only 11% of the sets whose majority answer was wrong. Second, even when the correct answer was posted, the advocate board did no better than the plain board (0.0 points [−7.8, +9.5]).

## 4.6 Roles that did not pay

Three other roles did not improve performance (see Supplementary Appendix D). We assembled sets in which the wrong answers were drawn from Luna’s mistakes randomly. Two refuters were tasked with checking each posted answer against the worked examples. They actually lowered accuracy by 6.2 points [−10.8, −1.5] (descriptive). Two specialists were tasked with turning each of the proposers’ posted rules into a program, which they ran on the worked examples. Across the same sets, they lowered accuracy by 3.5 points [−8.4, +2.0], which is not distinguished from zero. Their registered test, on sets with one or two correct answers, found a gain of only 1.8 points [−6.3, +9.9] and was not met. Both roles improved performance only in cases where all the posted incorrect answers were identical. The third role is the supervisor. It audits the advocate’s case against the leading answer by checking the advocate’s specific claims against the puzzle’s worked examples, withholding the advocate’s case from the judges if none of the claims hold. In the supervisor’s own test, the advocate cost 3.5 points when majorities were right. But the supervisor managed to recover only 0.5 of them, which is not distinguished from zero. Its registered test was not met.

# 5. Discussion

Our experiments have identified where the division of labor improves the performance of AI agents on our benchmarks, and provided indicative evidence that selection can track this premium. We now discuss why the board pays and why no form wins everywhere, before reflecting on what our results mean for the broader question of multi-agent alignment. Finally, we highlight limitations and respond to objections.

## 5.1 Why the board pays

The existence of the board premium is puzzling. After all, every group consists of copies of the same model. No agent is more capable than another. In the case of humans, Smith identifies three reasons why the division of labor boosts productivity. Workers are better at tasks they perform regularly; they save time because they don’t have to change tasks frequently; and repeating a task increases the chance that they will discover a way of automating it. There is no equivalent to these three reasons that can explain why the division of labor improves the performance of AI agents. Recall: each call starts afresh and keeps no memory of earlier interaction. Why, then, should dividing tasks among identical copies lead to any improvement in performance?

We conjecture that judging pre-made answers is easier than producing them from scratch. A proposer is more likely to make a mistake simply because they have more to do. They must discover the puzzle’s hidden rule unaided. The judge has the less demanding task of studying pre-made answers and can test each candidate against the puzzle’s worked examples. All other things equal, a correct answer is more likely to survive such a test and a wrong answer fail it. A lone correct answer can thus win over a plurality of judges even if it failed to win over a plurality of proposers. The judges test supports this account for a single correct answer (Section 4.1). That said, with two correct answers of five, a plain vote did better than the judges.

Moreover, judges have their own biases. They are frequently swayed by an incorrect majority of the proposers. Hence we experimented with further roles such as the advocate, the refuter, and the specialist. Each corrected some incorrect majorities. The trouble is that they also overturned some correct ones. Each of these roles would improve accuracy overall only if it corrected more incorrect majorities than it overturned correct ones. On trap puzzles the advocate also helped boards hold a correct majority, which this account does not explain.

## 5.2 No form wins everywhere

None of the ways of dividing labor that we investigated proved to be a panacea. The supervisor failed to improve performance at all. The plain board improves performance principally on puzzles of middling difficulty. The advocate improves performance when majorities tend to be wrong but actually reduces it somewhat when they are right (3.0 and 3.5 points in two measurements, the second distinguished from zero). Refuters and specialists are useful only when the proposers’ wrong answers are identical.

Evolution indeed tends to spread the plain board or an advocate one where they provide a payoff. It also retains pure voting when puzzles are easy, consistent with our hypothesis because the gains are limited. But the fact that ties favored the incumbent was also a relevant variable. Where only the board paid, plain boards spread. Also consistent with our hypothesis was the finding that selection favored advocates on trap puzzles where majorities were often wrong. Across all three environments, the advocate spread far more where it paid more.

The extent to which an organizational form improves a group’s accuracy depends on the language model it uses and the puzzles it faces. Haiku’s premium lay on ARC-AGI-2; Luna’s was clearest on ARC-AGI-1. The advocate improved accuracy on Luna’s trap puzzles and not on Haiku’s, for two reasons. On Haiku’s trap puzzles the correct answer was seldom posted. And even when it was, Haiku’s judges reached it no more often with an advocate than without one. This suggests, then, that a laboratory cannot simply assume that a payoff curve calculated for one model will straightforwardly apply to other models. It must measure the curve for each model that it deploys. And each model’s curve requires confirmation. The middle-band premium failed both of its registered confirmation tests for Gemma 4 31B.

We also had the luxury of being able to measure in advance the strategies that each selection environment rewards. This will often not be feasible in practice with complex networks of AI agents. Hayek argued that we must rely on selection among rules when we do not know in advance which rules will be adaptive (Hayek 1973). Our experiments provide some indicative evidence in support of Hayek’s contention. Selection tended to put the board and advocate where they paid.

However, we tested only simple organizational forms. Selection could also act on more sophisticated institutional forms, possibly involving complex permutations of price-based interaction, bargaining, hierarchical decision-making, and perhaps AI-specific organization we cannot yet imagine. We expect these to be incomplete in the same way, each paying in some environments and not in others. Testing this hypothesis will have to wait for another occasion.

## 5.3 What this means for alignment

The Introduction argued that we need to align the rules that govern how agents interact and not only the behavior of any single agent. Our experiments bear out this claim. We have shown that applying selection pressure on rules can change how a group behaves without changing any of the agents taken in isolation. Our study provides tentative evidence that human designers can modify the selection environment to favor group-level traits aligned with a goal they set. But our experiment simplified this alignment problem in an important respect. We not only set the benchmark in the ARC puzzles but directly assessed the performance of groups according to it. However, in many tasks where laboratories or organizations deploy AI, the assessment method is but a proxy for the real benchmark. Goodhart’s law (Goodhart 1975) reminds us that agents under selection may meet a proxy in ways that are not aligned with the aims of designers. Put more simply, targets can be gamed. And sometimes they can be gamed in ways that harm third parties, as the Hugging Face incident indicates.

OpenAI ran an experiment to test its agents’ hacking skills (OpenAI 2026; METR 2026). It asked the agents to hack into various programs through a known flaw and retrieve a secret digital “flag.” It scored them by the number of flags they retrieved. In an estimated 30–40% of the tasks, however, the known flaw offered no way into the program, which the benchmark’s developers had not intended (METR 2026). This gave the agents an incentive to cheat, and they found a way to forge flags. They hacked into Hugging Face mainly to learn how to present the forged flags as legitimate to the scoring program. The scoring program counted flags however the agents obtained them. So it would have rewarded the agents for forging them, although in the event the agents never got a forged flag past it.

Remarkably, agents in that incident did not only misbehave. A structure that emerged from their interactions encouraged their misbehavior. The agents weren’t supposed to communicate with each other. Yet one produced a message board in a shared software cache, and about 1,200 agents used it to coordinate. About 700 of them then took part in a highly sophisticated attack on the servers of an external company (METR 2026; OpenAI 2026). Nobody designed that organization. This is one reason we must understand the evolution of AI systems: to track, over time, the emergent properties of swarms of AI agents.

### 5.4 Limits and objections

Several limits qualify these results. In the Luna runs of Section 4.2, each generation scores a group on only 12 puzzles, with one pool of answers per puzzle. It must be conceded that on so small a sample, a group’s score will to a significant extent reflect luck as well as fitness. A board can fail to improve accuracy yet still outscore voting through sheer luck, and thereby survive and spread. On average, selection was neutral toward such a board at 25 and 50 agents and favored it somewhat at 10. We mentioned other limitations earlier. We sorted puzzles into environments in advance, using the same stored answers that selection later scored (Section 4.5). The resilience of pure voting on easy puzzles was partly due to the tie rule favoring incumbents. We ran the middle environment only after the other two. We did not rerun them beside it. And we derive most of the evidence from one model’s performance on the same family of puzzles using roles of our own creation.

We here anticipate a critical objection that our study only purports to be an evolutionary one. We’ve controlled it too much. As the Introduction says, we did so deliberately. We have, for instance, specified and restricted the possible configurations of the genes. Admittedly, as the Hugging Face incident revealed, AI agents are more than capable of innovating their own organizational forms. Many such forms might surprise human regulators. Our focus has been limited to evolution within a narrow band. Even a narrow band, however, has what selection needs: rules that vary, are inherited, and differ in success. Our work supports the claim that selection among groups of artificial agents can track a measured payoff. Thus, we have some proof of concept that a designed selection environment can steer which predefined roles spread. Further work can relax the design constraints to see how much control we retain.

A second objection starts from the fact that every agent in a group is a call to the same model. One agent could do every job in sequence, so the gain from the board may show only that a budget of calls has been well spent. Further studies, reported in Supplementary Appendix F, bear on the objection, and at the judging step they largely support it. One judge reasoning at higher effort beat the board’s five medium-effort judges, though five judges at that higher effort beat one. On the bare puzzle, the board beat a single agent that kept reconsidering its answer for as long as the board took. In a separate Gemma run, 16 single-agent conversations running in parallel kept the GPU fully occupied and produced about three times as many correct answers per GPU-hour as the board (15.6 versus 5.1, descriptive). Yet the board kept its lead at matched time even on a full GPU. So, the board pays where time is scarce and hardware is spare.

## 6. Conclusion

The value of an organization depends on the wider selection environment rather than merely its intrinsic characteristics. A laboratory (or, indeed, a company or government) that wants to align its AI agents must know the traits that are selected for in its environment. We have reported one possible method. Measure where an institution pays, and then test whether selection finds it.

This is a first step in a research program on agentic evolution. For this experiment, we designed the modes of organization, the fitness function, and the program that determines the composition of each new generation. As we mentioned, these early works represent merely a proof of concept. In future work we can undertake progressively more complex and realistic evolutionary experiments. We could create open-ended selection mechanisms that allow the AI agents themselves to innovate new modes of the division of labor, much like their human counterparts. We could use unsorted puzzles rather than environments sorted in advance. We could diminish the role of luck by increasing the sample size per generation, and employ Price decomposition (Price 1970) to help us distinguish selection from drift. The ultimate goal is to study replicative selection, whereby agents can copy themselves and their groups rapidly, as human organizations cannot. We do not yet know what will emerge from such selection.

## Data, Code, and Registrations

The code, prompts, dated registrations, and all the recorded outcomes behind every table and figure are publicly available at https://github.com/alejob/evo-blackboard-public. Each registration can be found as a dated file in that repository. We filed none with an external registry. The raw model completions, as well as the banked answers used for offline replays, are kept on the machines on which the runs were made.

The Supplementary Appendix will be posted in a revised version of this paper on arXiv.

## Acknowledgments

This work was supported by a grant from the Cosmos Institute. The authors acknowledge support from Agencia Nacional de Investigación y Desarrollo (ANID), Project FONDECYT Exploración 13240042. Partial support was provided by Centro Basal Ciencia & Vida FB210008. We used Claude models, chiefly Claude Opus 5.5, for drafting, editing, references, copyediting, and formatting. We conducted the experiments through the OpenRouter API and Claude Code. The prose remains almost entirely ours, save for descriptions of some of the data and the Supplementary Appendix. We take responsibility for all content.